\documentclass[lettersize,journal]{IEEEtran}
\usepackage[T1]{fontenc}
\usepackage{amsmath,amsfonts}
\usepackage{array}
\usepackage[caption=false,font=normalsize,labelfont=sf,textfont=sf]{subfig}
\usepackage{placeins}
\usepackage{textcomp}
\usepackage{stfloats}
\usepackage{url}
\usepackage{verbatim}
\usepackage{graphicx}
\usepackage{cite}
\usepackage{booktabs}   % 用于三线表
\usepackage{arydshln}   % 用于表格虚线分隔
\usepackage{multirow}   % 用于合并多行单元格
\usepackage{ragged2e} % 可选，用来控制换行对齐
\usepackage{makecell}   % 用于 \makecell 实现单元格内换行
\usepackage{amssymb}  % For the checkmark symbol (\checkmark)
\newcolumntype{C}[1]{>{\centering\arraybackslash}m{#1}}

\begin{document}

% \title{View-Aware Mixture-of-Experts for Multi-Modal Aerial Person Re-Identification: A Challenging Benchmark}
% \title{Modality and Aerial Viewpoint Enhancement Network for Multi-Modal Aerial Person Re-Identification: A Challenging Benchmark}
\title{Modality-View Collaborative Expert Learning for Multi-Modal Aerial Person Re-Identification: A New Benchmark}

\author{Fuhu Wu, Zhixing He, Xixi Wan, Zi Wang$^{*}$, Aihua Zheng$^{*}$, and Dong Geng%
\thanks{Fuhu Wu and Zhixing He are with the School of Computer Science and Technology, Anhui University, Hefei 230601, China (e-mail: \mbox{wufuhu@ahu.edu.cn}; \mbox{xinmu.hzx@gmail.com}).}%
\thanks{Xixi Wan and Aihua Zheng are with the School of Artificial Intelligence and the State Key Laboratory of Opto-Electronic Information Acquisition and Protection Technology, Anhui University, Hefei 230601, China, and also with Anhui Provincial Key Laboratory of Intelligent Detection and Diagnosis for Traffic Infrastructure, Hefei 230032, China (e-mail: xixiwan11@163.com; ahzheng214@foxmail.com).}%
\thanks{Zi Wang is with the School of Biomedical Engineering, Anhui Medical University, Hefei, China, and also with the Anhui Provincial Key Laboratory of Multimodal Cognitive Computation, Anhui University, Hefei, China (e-mail: ziwang@ahmu.edu.cn).}%
\thanks{Dong Geng is with Anhui Jiaojian Traffic Development \& Research Center Co., LTD. (e-mail: fa923259253@outlook.com).}%
\thanks{This research is supported by the National Natural Science Foundation of China under Grant 62372003, and the Open Project of Anhui Provincial Key Laboratory of Multimodal Cognitive Computation, Anhui University, under Grant MMC202510.}%
\thanks{Corresponding Authors: Zi Wang (ziwang@ahmu.edu.cn) and Aihua Zheng (ahzheng214@foxmail.com).}%
}


\maketitle

\bstctlcite{BSTcontrol}

\begin{abstract}

Multi-modal aerial person re-identification (ReID) aims to retrieve the same pedestrian across images captured by unmanned aerial vehicles (UAVs) using complementary multi-modal information.
Unlike conventional ground multi-modal ReID or single-modal aerial ReID, this task simultaneously faces modality heterogeneity caused by different imaging mechanisms and severe viewpoint variations introduced by dynamic UAV motion.
However, existing methods are not designed to handle both challenges jointly.
To this end, we propose the Modality-View Collaborative Expert (MVCE) network, a unified framework for multi-modal interaction and aerial viewpoint enhancement.
We first design a Modality Mutual Enhancement (MME) block that enhances local fine-grained details and global context across modalities.
We then propose a View-Aware Mixture of Experts (VA-MoE) module to model aerial viewpoint variations.
VA-MoE applies Feature Rotation Augmentation (FRA) to simulate spatial rotations in the feature space and routes the rotated features to shared and view-specific experts.
We also construct MAP1233, a large-scale benchmark dedicated to multi-modal aerial person ReID.
It contains 131,628 images in spatially aligned RGB and thermal infrared (TIR) pairs, captured by a UAV with coaxial dual lenses under daytime and nighttime conditions, at different flight altitudes, and from diverse viewpoints.
On MAP1233, MVCE achieves 53.1\% mAP and 67.0\% Rank-1 accuracy, outperforming the best ground multi-modal and UAV single-modal methods by 4.1\% and 4.7\% mAP, respectively.

\end{abstract}

% \begin{IEEEkeywords}
% Aerial person re-identification, mixture of experts, multi-modal interaction, unmanned aerial vehicle, view-aware learning.
% \end{IEEEkeywords}


\section{Introduction}

\begin{figure}[t]
    \centering
    \makebox[\columnwidth][c]{%
        % \hspace*{1.3cm}
        \includegraphics[width=1.0\columnwidth]{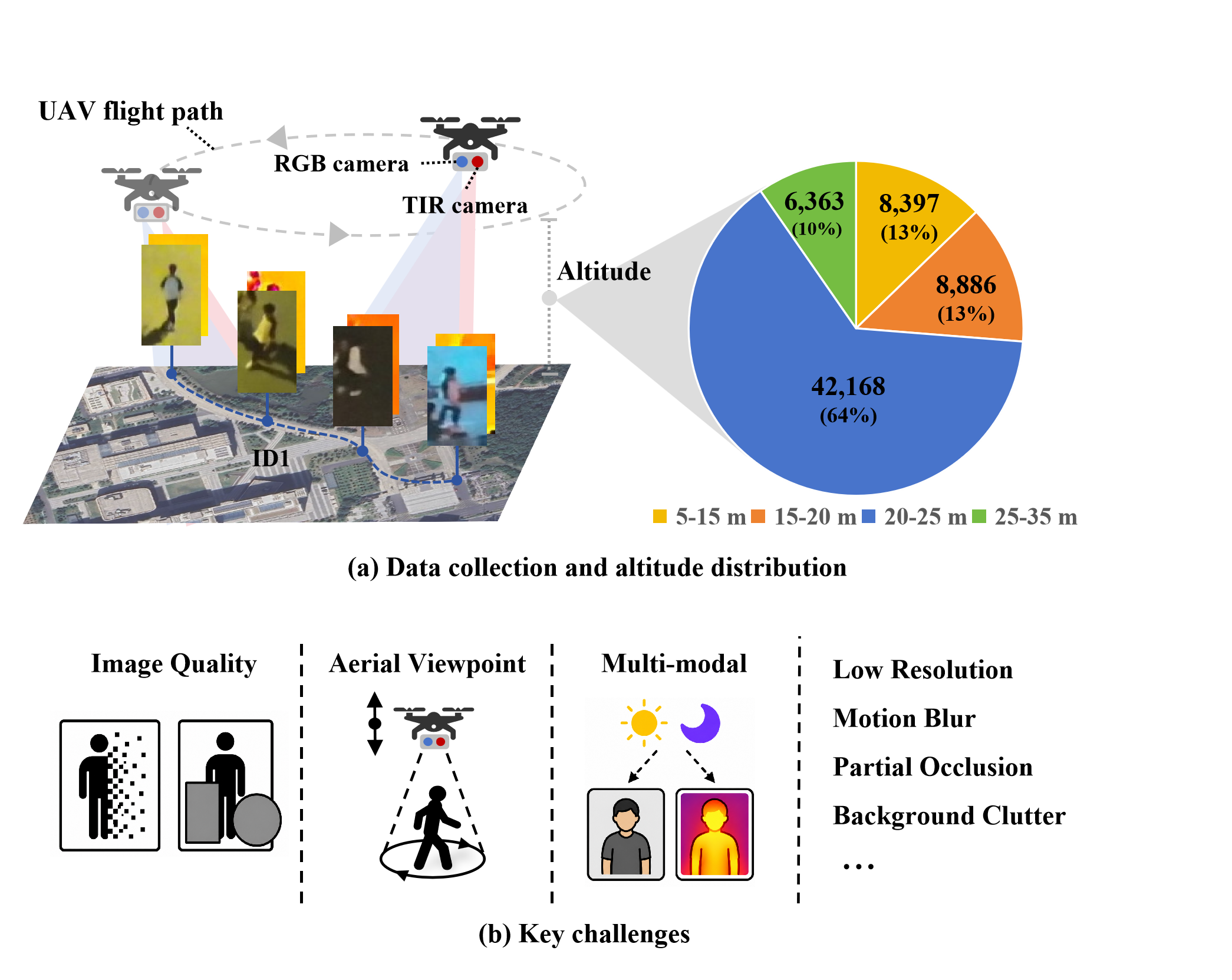}
    }
    % \caption{(a) UAV data collection setup, where pedestrians are captured from different flight altitudes and viewpoints. (b) Sample-count distribution of RGB--TIR image pairs across different altitude ranges. (c) Examples of modality heterogeneity between RGB and TIR. (d) Examples of samples under UAV viewpoints, showing viewpoint challenges caused by top-down perspectives. (e) Overview of the proposed framework.}    
    \caption{
    % Overview of the proposed MAP1233 benchmark and MVCE framework. (a) MVCE performs multi-modal interaction and view-aware expert learning for multi-modal aerial person ReID. (b) MAP1233 is collected using a UAV equipped with multi-modal cameras across different altitude ranges. (c) Representative challenges in MAP1233, including image quality degradation, aerial viewpoint variation, and multi-modal heterogeneity.
    (a) MAP1233 is collected using a UAV equipped with multi-modal cameras across different altitude ranges. (b) Representative challenges in MAP1233, including image quality degradation, aerial viewpoint variation, and multi-modal heterogeneity.
    }
    \label{fig:motivation}
\end{figure}

\IEEEPARstart{P}{erson} Re-Identification (ReID) aims to retrieve the same pedestrian across non-overlapping camera views and has been widely studied in conventional ground-camera scenarios, where most methods rely on RGB images captured by fixed surveillance cameras~\cite{1501,bot,review1,phgcn_tmm}. With the rapid growth of low-altitude Unmanned Aerial Vehicle (UAV) applications, person ReID has been extended to UAV platforms, where aerial person ReID benefits from flexible viewpoints and wide-area observation~\cite{zhang2020prai1581,uavhuman,rottrans,uav-reid-survey-2025}. Meanwhile, with the increasing availability of multi-modal sensing devices, multi-modal person ReID has also attracted growing attention by exploiting cues from multiple modalities such as RGB, near-infrared (NIR), and thermal infrared (TIR) to improve retrieval robustness under challenging illumination conditions~\cite{zheng2021rgbnt201,wang2025allday843}. These two research directions provide different advantages: aerial person ReID offers flexible aerial observation and diverse viewpoints, while multi-modal person ReID provides complementary appearance and thermal information for robust identity representation. However, existing studies rarely explore how to jointly exploit these two advantages in a unified retrieval setting. To fill this gap, we explore \textbf{multi-modal aerial person ReID}, which aims to retrieve pedestrians across UAV-captured images by jointly leveraging multi-modal information and flexible aerial-view observations.

Although ground multi-modal person ReID and aerial single-modal person ReID have both made substantial progress~\cite{zheng2021rgbnt201,wang2025allday843,zhang2020prai1581,rottrans}, existing studies still have several key limitations when applied to this task. 
Ground multi-modal ReID methods are designed for fixed cameras and mainly perform high-level modality fusion, so they rarely exploit shallow, spatially aligned RGB-TIR interaction and do not consider UAV-induced viewpoint variations~\cite{zheng2021rgbnt201,wang2025allday843,htt,top,editor,promptma}. 
Existing aerial person ReID methods mainly address viewpoint variations through rotation-invariant modeling or aerial-ground view-aware alignment, but they are not specifically designed for paired RGB-TIR aerial observations~\cite{zhang2020prai1581,rottrans,RoExViT,vdt}.
Therefore, this task is not a straightforward extension of either ground multi-modal ReID or single-modal aerial ReID, since it must simultaneously address modality heterogeneity and viewpoint variation~\cite{mpreid,uav-reid-survey-2025}.

To address these challenges, we propose the Modality-View Collaborative Expert (MVCE) network, a unified dual-stream Transformer framework for this task. MVCE handles these two challenges through multi-modal interaction and view-aware expert learning. For modality heterogeneity, we introduce a Modality Mutual Enhancement (MME) block into intermediate Transformer layers to enhance local details and global semantic representations across modalities. MME consists of Local Fine-grained Enhancement (LFE) and Global Context Enhancement (GCE). LFE performs spatially aligned patch-level interaction between RGB and TIR tokens, enabling each modality to adaptively aggregate local cues from the other modality. GCE exchanges a lightweight enhancement token between the two streams, allowing cross-modal global semantics to propagate through Transformer layers. For viewpoint variation, we propose a View-Aware Mixture of Experts (VA-MoE) module to enhance view-shared and view-specific representation learning. VA-MoE first applies Feature Rotation Augmentation (FRA) to generate rotation-augmented tokens in the feature space. Shared experts capture information common to all UAV viewpoints, while view-specific experts model viewpoint-dependent appearance variations.

To evaluate this task, we construct MAP1233, a large-scale multi-modal aerial person ReID benchmark with spatially aligned RGB-TIR image pairs. 
MAP1233 contains 1,233 pedestrian identities and 131,628 images, covering both daytime and nighttime conditions. 
As illustrated in Fig.~\ref{fig:motivation}(a), the dataset provides paired RGB-TIR pedestrian images captured by a UAV platform across different altitude ranges.
During data collection, the UAV continuously changes its altitude, viewpoint, and motion state, producing rich variations in pedestrian scale, pose, and appearance.
As shown in Fig.~\ref{fig:motivation}(b), MAP1233 covers diverse challenges, including image quality degradation, aerial viewpoint variation, and multi-modal heterogeneity.
% As shown in Fig.~\ref{fig:motivation}(c), MAP1233 naturally reflects key challenges of this task, including modality heterogeneity between RGB and TIR images and severe viewpoint variation caused by top-down perspectives, platform rotation, and motion-induced appearance changes.
Experiments on MAP1233 show that MVCE outperforms both ground multi-modal and UAV single-modal ReID methods.

The main contributions are as follows:
\begin{itemize}
\item We introduce \textbf{multi-modal aerial person ReID}, which jointly exploits multi-modal information and diverse UAV viewpoints. We also develop a dedicated method and a large-scale benchmark for this task.

\item To alleviate modality heterogeneity, we propose an MME block. MME integrates LFE for spatially aligned patch-level interaction and GCE for cross-modal global semantic exchange.

\item To handle UAV-induced viewpoint variations, we propose VA-MoE, which uses FRA to simulate feature-space rotations and view-shared and view-specific experts to learn viewpoint-aware representations.

\item We construct \textbf{MAP1233}, a large-scale benchmark with 1,233 identities and 131,628 spatially aligned RGB-TIR images. It covers diverse UAV-viewpoint and multi-modal challenges, enabling evaluation under realistic UAV deployment scenarios.

\end{itemize}

\section{Related Work}

\subsection{Multi-modal Person ReID}

Unlike conventional person ReID~\cite{li2014deepreid,1501,pcb,bot,review1} and cross-modal person ReID~\cite{sysu,regdb,ddag,llcm}, multi-modal person ReID aims to learn robust identity representations by jointly exploiting multiple sensing modalities available for each sample, such as RGB, NIR, and TIR~\cite{wu2025arbitrarymodalities}.
In terms of benchmark construction, RGBNT201~\cite{zheng2021rgbnt201} introduced synchronized RGB, NIR, and TIR observations and enabled systematic studies on multi-modal representation learning.
More recently, AllDay843~\cite{wang2025allday843} extended this setting to all-day retrieval by covering different time periods, weather conditions, cross-time retrieval, and modality-missing cases.
Nighttime ReID studies also show the difficulty of pedestrian retrieval under degraded illumination~\cite{zhao2025nightreid,lu2025nighttime}.
These studies show the value of multi-modal data for long-term ground surveillance.

% Existing multi-modal person ReID methods have also evolved from CNN-based fusion frameworks to Transformer-based architectures. Early methods usually adopted multi-branch CNN architectures and hierarchical fusion strategies to combine modality-specific and shared features~\cite{zheng2021rgbnt201}. With the development of Vision Transformers~\cite{vit}, recent methods increasingly perform multi-modal interaction at the token level, including token permutation, token selection, prompt interaction, sparse expert routing, and feature decoupling~\cite{top,editor,MFRnet,promptma,demo}. Some recent studies further introduce CLIP-based priors or sequence modeling modules to enhance multi-modal representation learning~\cite{idea,mambapro,icplreid_tmm,deep_tmm}.
% Existing ground multi-modal ReID methods are mainly designed for fixed-camera settings and usually emphasize high-level feature fusion, while shallow spatially aligned RGB-TIR interaction and UAV-induced viewpoint variations remain insufficiently explored.

Multi-modal person ReID methods have evolved from CNN-based fusion frameworks to Transformer-based architectures. Early methods usually adopted multi-branch CNN architectures and hierarchical fusion strategies to combine modality-specific and shared features~\cite{zheng2021rgbnt201}. With the development of Vision Transformers~\cite{vit}, recent methods increasingly perform multi-modal interaction at the token level, including token permutation, token selection, prompt interaction, sparse expert routing, and feature decoupling~\cite{top,editor,MFRnet,promptma,demo}. Some recent studies introduce CLIP-based priors or sequence modeling modules to enhance semantic guidance and multi-modal representation learning~\cite{idea,mambapro,icplreid_tmm,deep_tmm}.
Since these methods target fixed-camera surveillance, they mainly fuse modalities on high-level features and do not consider the viewpoint changes caused by UAV motion. In contrast, our LFE performs patch-level interaction on spatially aligned RGB-TIR tokens in shallow layers.

\subsection{Aerial Person ReID}

Aerial person ReID extends pedestrian retrieval from fixed ground-camera networks to UAV platforms~\cite{zhang2020prai1581,uav-reid-survey-2025}. Compared with conventional ground-camera settings, UAV observation introduces scale variation, background interference, top-down views, and in-plane rotations due to flight altitude changes, camera tilt, and platform motion~\cite{zhang2020prai1581,rottrans,uav-reid-survey-2025}. PRAI-1581~\cite{zhang2020prai1581} established a large-scale aerial benchmark with viewpoint, resolution, and pose variations, while UAV-Human~\cite{uavhuman} provides UAV-captured pedestrian data with appearance variations and aerial observation conditions. Recent aerial-ground person ReID studies extend person retrieval to cross-view matching between UAV and ground cameras~\cite{agreid,agreidv2,secap,svprreid,visa,hambarde2026geometry}. However, these aerial-ground datasets are mainly designed for cross-view matching. MP-ReID~\cite{mpreid} and AG-VPReID.VIR~\cite{nguyen2025ag} add infrared or thermal sensing to UAV and ground cameras, but they target cross-modality and aerial-ground cross-platform matching rather than the fusion of spatially aligned RGB-TIR pairs. As a result, UAV-specific factors such as altitude changes, top-down views, platform rotation, and motion-induced degradation are rarely studied with spatially aligned multi-modal inputs.

Recent aerial person ReID methods mainly focus on learning viewpoint-robust representations under UAV-induced appearance changes. 
Transformer-based models have been increasingly adopted due to their ability to capture long-range dependencies under large spatial variations~\cite{rottrans,RoExViT,vdt,uav-reid-survey-2025}. 
RotTrans~\cite{rottrans} performs rotation modeling in the feature space to avoid the information loss and boundary noise caused by image-level rotation augmentation. 
RoExViT~\cite{RoExViT} further introduces multiple rotation tokens and a cross-camera similarity loss to address foreground target rotation and background style variation in UAV scenarios. 
Other UAV-related methods explore semantic guidance, perspective-invariant learning, visual feature refinement, or view-aware alignment to alleviate appearance discrepancies caused by viewpoint variations in UAV-related retrieval scenarios~\cite{vdt,agreid,agreidv2,secap,svprreid,visa}. 
These studies show the importance of explicit rotation and viewpoint modeling for aerial person ReID. However, existing aerial person ReID studies are still mainly conducted in RGB single-modal settings~\cite{zhang2020prai1581,rottrans,RoExViT,vdt,agreid,agreidv2,secap,svprreid,visa,uav-reid-survey-2025}. 
None of them jointly models spatially aligned RGB-TIR interaction and rotation-induced viewpoint variation, which is the setting addressed by MVCE.

\section{The MAP1233 Dataset}
This section describes the collection, annotation, partition, and characteristics of MAP1233.
\subsection{Dataset Collection}
To construct MAP1233 as a benchmark for multi-modal aerial ReID, we employed a DJI Mavic 3T UAV equipped with integrated coaxial dual lenses to capture paired RGB-TIR imagery. Since fixed-camera setups are not suitable for dynamic UAV applications, we developed a dynamic data collection strategy. Rather than adhering to predefined static flight paths, pilots performed continuous tracking of pedestrian targets. During this process, the UAV performed a series of movements, including hovering, cruising, rotating, and changing altitude and focal length, to capture pedestrians from different viewpoints and scales across a wide altitude range.

To simulate the cross-camera setting commonly used in ReID, we partitioned each continuous flight trajectory into preliminary segments based on the UAV's real-time GPS coordinates and distance thresholds, and then manually adjusted the segments to avoid assigning nearly identical neighboring samples to different camera IDs. This resulted in 25 camera IDs, each corresponding to a distinct spatio-temporal segment with noticeable viewpoint or position changes.

\subsection{Data Annotation}
Due to the limitations of automatic annotation algorithms for aerial, nighttime, and multi-modal data, we employed a manual annotation process to ensure high-quality labels. The protocol proceeded as follows: first, frames were extracted from the videos at a fixed interval of 1.5 seconds. Next, annotators manually drew bounding boxes for each pedestrian identity across the paired RGB and TIR frames. By restricting the trajectory of a single identity to a specific video segment, we avoided the need for complex cross-video identity association. Based on the GPS-based trajectory division described earlier, we inspected the samples within each camera ID, manually refining the segment boundaries when necessary and removing low-quality samples. Finally, based on the bounding box coordinates, we cropped the samples to construct the paired RGB-TIR pedestrian images for the ReID task.
\begin{figure*}[htbp]
    \centering
    \includegraphics[width=1.0\textwidth]{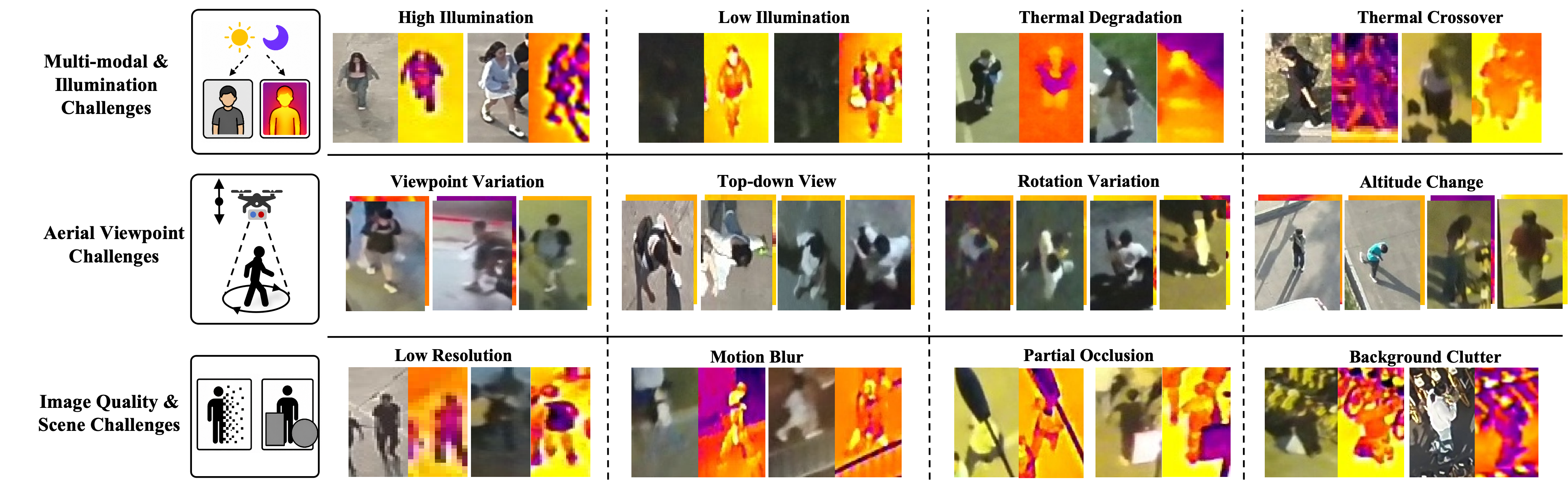}
    \caption{Representative challenge samples in MAP1233.}
    \label{fig:sum_challenges}
\end{figure*}

\begin{table*}[ht]
\centering
\small
\caption{Comparison of representative ReID datasets under different challenge factors.}
\label{tab:dataset_comparison}
\resizebox{\textwidth}{!}{%
\begin{tabular}{llcccccccccccccccc}
\toprule

\multicolumn{2}{c}{\multirow{2}{*}{\textbf{Datasets}}} 
& \multicolumn{12}{c}{\textbf{Challenges}} 
& \multirow{2}{*}{\textbf{\#IDs}} 
& \multirow{2}{*}{\textbf{\#Cameras}} 
& \multirow{2}{*}{\makecell[c]{\textbf{Altitude}\\\textbf{Range}}} 
& \multirow{2}{*}{\textbf{\#Images}} \\ 

\cmidrule(lr){3-14}

\multicolumn{2}{c}{} 
& PO & VV & LR & MB & BC & TV & RV & AC & HI & LI & TD & TC 
& & & & \\ 

\midrule

\multirow{2}{*}{\makecell[c]{UAV\\Single-modal}} 
& PRAI-1581~\cite{zhang2020prai1581}
& $\checkmark$ & $\checkmark$ & $\checkmark$ & $\times$ & $\checkmark$ & $\checkmark$ & $\checkmark$ & $\checkmark$ & $\times$ & $\times$ & $\times$ & $\times$ 
& 1,581 & 2 & 20--60 m & 39,461 \\ 

& UAV-Human~\cite{uavhuman}
& $\times$ & $\times$ & $\times$ & $\times$ & $\times$ & $\checkmark$ & $\times$ & $\checkmark$ & $\times$ & $\checkmark$ & $\times$ & $\times$ 
& 1,144 & 1 & 2--8 m & 41,290 \\ 

\midrule

\multirow{2}{*}{\makecell[c]{Ground\\Multi-modal}} 
& RGBNT201~\cite{zheng2021rgbnt201}
& $\checkmark$ & $\checkmark$ & $\checkmark$ & $\checkmark$ & $\checkmark$ & $\times$ & $\times$ & $\times$ & $\checkmark$ & $\checkmark$ & $\times$ & $\checkmark$ 
& 201 & 4 & Fixed & 14,361 \\ 

& AllDay843~\cite{wang2025allday843}
& $\checkmark$ & $\checkmark$ & $\checkmark$ & $\checkmark$ & $\checkmark$ & $\times$ & $\times$ & $\times$ & $\checkmark$ & $\checkmark$ & $\times$ & $\checkmark$ 
& 843 & 6 & Fixed & 91,371 \\

\midrule

\makecell[c]{UAV\\Multi-modal} 
& \textbf{MAP1233 (Ours)}
& $\checkmark$ & $\checkmark$ & $\checkmark$ & $\checkmark$ & $\checkmark$ & $\checkmark$ & $\checkmark$ & $\checkmark$ & $\checkmark$ & $\checkmark$ & $\checkmark$ & $\checkmark$ 
& 1,233 & 25 & 5--35 m & 131,628 \\ 

\bottomrule
\end{tabular}%
}

\vspace{1mm}
\footnotesize
\emph{Note:} PO, VV, LR, MB, BC, TV, RV, AC, HI, LI, TD, and TC denote partial occlusion, viewpoint variation, low resolution, motion blur, background clutter, top-down view, rotation variation, altitude change, high illumination, low illumination, thermal degradation, and thermal crossover, respectively.
\end{table*}

\subsection{Dataset Partition and Characteristics}

The MAP1233 dataset contains 1,233 identities and 131,628 images, evenly divided between RGB and TIR modalities. It covers both daytime and nighttime conditions. We randomly split the dataset into 833 identities for training and 400 identities for testing. The training set includes 249 daytime identities and 584 nighttime identities, while the test set contains 105 daytime identities and 295 nighttime identities. During evaluation, 10 samples of each test identity are randomly selected as queries and excluded from the gallery. Retrieval is performed under a cross-camera protocol, where only gallery images captured by different camera IDs are considered.

Table~\ref{tab:dataset_comparison} compares MAP1233 with representative UAV single-modal and ground multi-modal datasets in terms of challenge factors, scale, and altitude range. Beyond its large-scale paired RGB-TIR setting, MAP1233 reflects the key difficulties of this task in realistic UAV scenarios. Fig.~\ref{fig:sum_challenges} organizes representative samples into three groups, namely multi-modal and illumination challenges, aerial viewpoint challenges, and image quality and scene challenges. These difficulties mainly arise from modality heterogeneity and UAV-induced appearance variations.

% \textbf{Multi-modal and Illumination Challenges.}
% RGB and TIR images exhibit clear modality heterogeneity under real aerial conditions.
% During day-and-night UAV operations, illumination changes such as high illumination and low illumination degrade RGB appearance, while variations in ambient temperature and imaging distance reduce the contrast and texture details of TIR images.
% In addition, thermal degradation and thermal crossover further weaken pedestrian-background separability in the thermal modality.

% \textbf{Aerial Viewpoint Challenges.}
% The complex flight trajectories of UAVs, including hovering, cruising, pitching, platform rotation, and rapid altitude changes, introduce challenges distinct from fixed-camera scenarios.
% These motions lead to viewpoint variation, top-down observations, in-plane rotations, and altitude-induced scale changes, resulting in substantial appearance variation of the same identity.

% \textbf{Image Quality and Scene Challenges.}
% Beyond modality and viewpoint factors, real UAV acquisition also suffers from common visual degradations, including low resolution, motion blur, partial occlusion, and background clutter.
% These factors reduce pedestrian details, disturb local body cues, and introduce background interference, further increasing the difficulty of reliable pedestrian retrieval in realistic UAV scenarios.

\textbf{Multi-modal and Illumination Challenges.}
RGB and TIR images exhibit clear modality heterogeneity under real aerial conditions.
Illumination changes degrade RGB appearance, while variations in ambient temperature and imaging distance reduce TIR contrast and texture details.

\textbf{Aerial Viewpoint Challenges.}
UAV motions such as hovering, cruising, pitching, platform rotation, and altitude changes introduce viewpoint variation, top-down observations, in-plane rotations, and scale changes, causing large appearance variations.

\textbf{Image Quality and Scene Challenges.}
Real UAV acquisition also suffers from low resolution, motion blur, partial occlusion, and background clutter, which reduce pedestrian details and introduce interference for reliable retrieval.

\begin{figure*}[t]
    \centering
    \makebox[\textwidth][c]{%
        \includegraphics[width=0.9\textwidth]{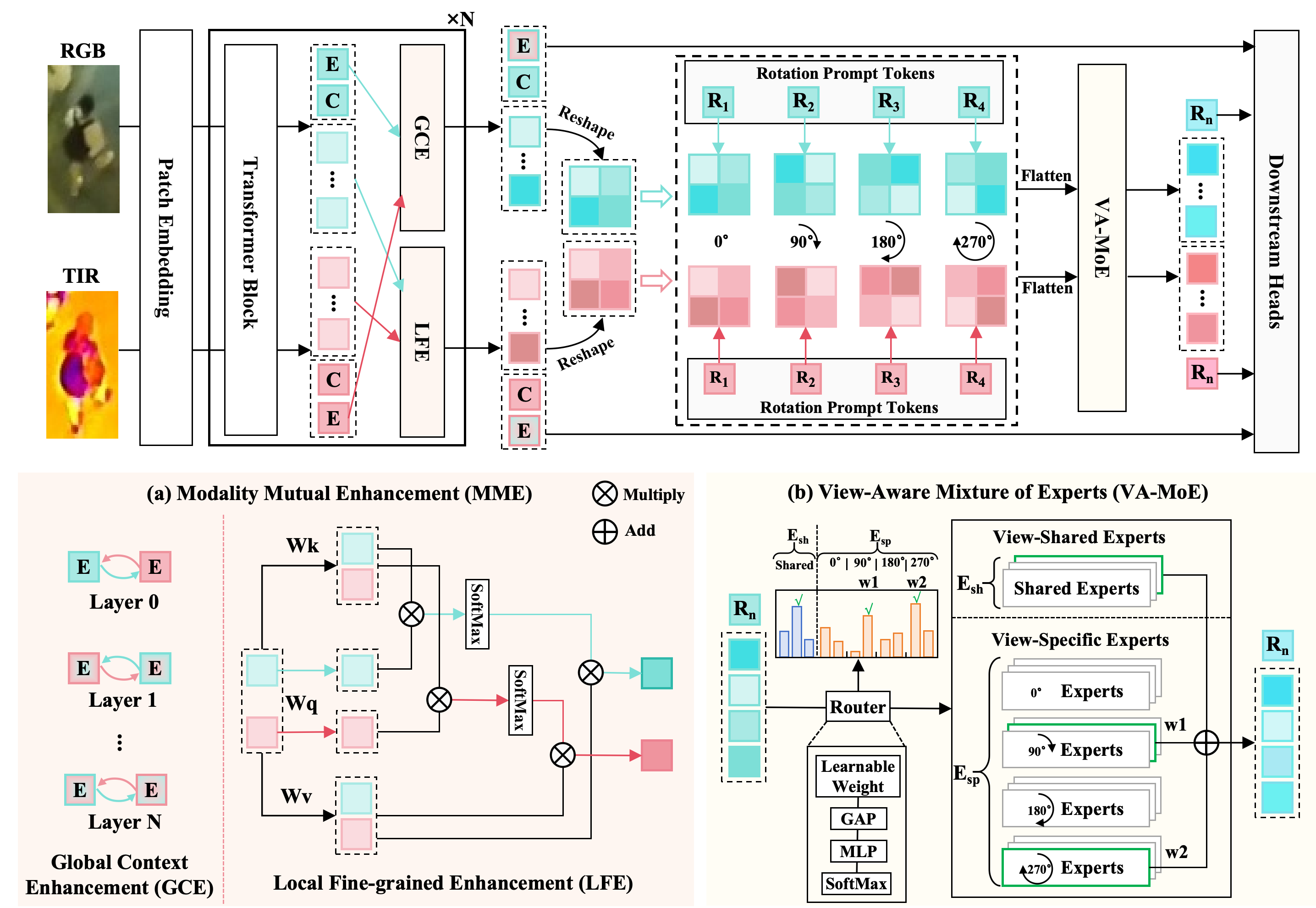}
    }
    % \caption{Overview of our proposed framework. A Modality Mutual Enhancement (MME) block uses Local Fine-grained Enhancement (LFE) and Global Context Enhancement (GCE) to enhance spatial details and exchange deep semantics between the RGB and TIR streams. The Feature Rotation Augmentation (FRA) module then applies geometric transformations on the patch tokens to simulate aerial spatial rotations. Finally, the View-Aware Mixture of Experts (VA-MoE) routes the augmented features to shared and view-specific experts for viewpoint-aware feature learning.}
    \caption{Overview of the proposed MVCE framework. MME enhances local and global RGB-TIR interaction through LFE and GCE. FRA generates rotation-augmented tokens, and VA-MoE routes them to shared and view-specific experts for viewpoint-aware representation learning.}
    \label{fig:framework}
\end{figure*}

\section{Methodology}

As shown in Fig.~\ref{fig:framework}, our framework adopts a weight-sharing dual-stream ViT backbone, where paired RGB and TIR images are processed by parallel Transformer streams.
LFE and GCE are applied to selected blocks for modality interaction, and the enhanced features are then fed into FRA and VA-MoE for UAV-induced viewpoint modeling.

\subsection{Modality Mutual Enhancement}

The MME block introduces RGB-TIR interaction into intermediate Transformer features.
For notation clarity, superscripts indicate the layer index, while subscripts specify the modality and token type.
Uppercase letters denote token sequences, and lowercase letters denote individual tokens.
To avoid introducing excessive symbols, we use $\mathbf{Z}_m^{(l)}$ to denote the output sequence of the $l$-th Transformer block, and use $\tilde{\cdot}$ to denote modality-enhanced features.
For modality $m \in \{R,T\}$, we denote its complementary modality as $m'$, where $m'=T$ if $m=R$, and $m'=R$ if $m=T$.

At layer $l$, the input sequence of modality $m$ is:
\begin{equation}
\mathbf{X}_m^{(l)}
=
[
\mathbf{c}_m^{(l)},
\mathbf{e}_m^{(l)},
\mathbf{P}_m^{(l)}
],
\end{equation}
where $\mathbf{c}_m^{(l)} \in \mathbb{R}^{1 \times D}$ is the CLS token, 
$\mathbf{e}_m^{(l)} \in \mathbb{R}^{1 \times D}$ is the enhancement token, and 
$\mathbf{P}_m^{(l)} \in \mathbb{R}^{N \times D}$ denotes the patch token sequence.
The sequence is first processed by a standard Transformer block:
\begin{equation}
\mathbf{Z}_m^{(l)}
=
[
\mathbf{z}_{m,c}^{(l)},
\mathbf{z}_{m,e}^{(l)},
\mathbf{Z}_{m,p}^{(l)}
]
=
\mathrm{Block}^{(l)}
(
\mathbf{X}_m^{(l)}
),
\end{equation}
where $\mathbf{z}_{m,c}^{(l)}$, $\mathbf{z}_{m,e}^{(l)}$, and $\mathbf{Z}_{m,p}^{(l)}$ denote the output CLS, enhancement, and patch tokens, respectively.
After the Transformer computation, LFE enhances local patch tokens using spatially aligned cues from the other modality, while GCE exchanges global enhancement tokens to support cross-modal semantic propagation in subsequent layers.

\textbf{Local Fine-grained Enhancement.}
LFE performs fine-grained RGB-TIR interaction on local patch tokens by using spatially aligned cross-modal cues.
For each spatial location, the patch token of the target modality serves as the query, while both the native patch token and its spatially aligned complementary patch token are used to generate the key-value candidates.
In this way, LFE allows each modality to preserve its own local representation while adaptively introducing information from the other modality.
Considering efficiency and local structure preservation, LFE is applied only to selected shallow MME blocks, with its insertion depth analyzed in Table~\ref{tab:lfe_layers}.

Taking the $i$-th patch token in the $l$-th layer as an example, let 
$\mathbf{z}_{m,i}^{(l)} \in \mathbb{R}^{1 \times D}$ and 
$\mathbf{z}_{m',i}^{(l)} \in \mathbb{R}^{1 \times D}$ denote the spatially aligned patch tokens from modality $m$ and its complementary modality $m'$, respectively.
The query is generated from the target-modality token $\mathbf{z}_{m,i}^{(l)}$, while the keys and values are generated from both $\mathbf{z}_{m,i}^{(l)}$ and $\mathbf{z}_{m',i}^{(l)}$ through shared linear projections.
To control the contribution of the complementary modality, the paired tokens are concatenated and passed through an MLP-sigmoid network to obtain a gating weight:
\begin{equation}
\mathbf{g}_{m,i}^{(l)}
=
\sigma
\left(
\mathrm{MLP}
\left(
[
\mathbf{z}_{m,i}^{(l)};
\mathbf{z}_{m',i}^{(l)}
]
\right)
\right),
\end{equation}
where $\sigma(\cdot)$ denotes the sigmoid activation.

The complementary key is then modulated by the gating weight before computing the attention weights.
The target token attends to the native-complementary key pair and aggregates the corresponding values:
\begin{equation}
\boldsymbol{\alpha}_{m,i}^{(l)}
=
\mathrm{Softmax}
\left(
\frac{
\mathbf{q}_{m,i}^{(l)}
[
\mathbf{k}_{m,i}^{(l)};
\mathbf{g}_{m,i}^{(l)} \odot \mathbf{k}_{m',i}^{(l)}
]^\top
}
{\sqrt{d_k}}
\right),
\end{equation}
where $\mathbf{q}_{m,i}^{(l)}$ is projected from the target-modality token, 
$\mathbf{k}_{m,i}^{(l)}$ and $\mathbf{v}_{m,i}^{(l)}$ are projected from the native token, 
and $\mathbf{k}_{m',i}^{(l)}$ and $\mathbf{v}_{m',i}^{(l)}$ are projected from the aligned complementary token.
The updated patch token is obtained by residual aggregation:
\begin{equation}
\tilde{\mathbf{p}}_{m,i}^{(l)}
=
\mathbf{z}_{m,i}^{(l)}
+
\boldsymbol{\alpha}_{m,i}^{(l)}
\begin{bmatrix}
\mathbf{v}_{m,i}^{(l)} \\
\mathbf{v}_{m',i}^{(l)}
\end{bmatrix}.
\end{equation}

By applying this operation to all spatial locations, we obtain the LFE-enhanced patch sequence:
\begin{equation}
\tilde{\mathbf{P}}_m^{(l)}
=
[
\tilde{\mathbf{p}}_{m,1}^{(l)},
\tilde{\mathbf{p}}_{m,2}^{(l)},
\dots,
\tilde{\mathbf{p}}_{m,N}^{(l)}
].
\end{equation}

\textbf{Global Context Enhancement.}
While LFE focuses on local patch-level interaction, GCE exchanges enhancement tokens between RGB and TIR streams for global semantic interaction:
\begin{equation}
\tilde{\mathbf{e}}_m^{(l)}
=
\mathbf{z}_{m',e}^{(l)}.
\end{equation}

The output sequence of the MME block is then:
\begin{equation}
\mathbf{X}_m^{(l+1)}
=
[
\mathbf{z}_{m,c}^{(l)},
\tilde{\mathbf{e}}_m^{(l)},
\tilde{\mathbf{P}}_m^{(l)}
].
\end{equation}

Through this design, the exchanged global enhancement token is passed to the next layer together with the LFE-enhanced local patch tokens, enabling subsequent self-attention operations to propagate cross-modal semantic information.
After the designated MME blocks, both the CLS tokens and the enhancement tokens are extracted for ReID optimization.

\subsection{Feature Rotation Augmentation}

Inspired by feature-level rotation modeling in aerial ReID~\cite{rottrans,RoExViT}, FRA simulates UAV-induced spatial rotations on modality-enhanced patch tokens and assigns each rotation angle a learnable Rotation Prompt Token for view-aware expert routing.

For a given modality $m \in \{R,T\}$, we denote the modality-enhanced patch sequence as $\tilde{\mathbf{P}}_m \in \mathbb{R}^{N \times D}$, where $N=H \times W$ is the number of patch tokens and $D$ is the feature dimension.
Let $\Theta=\{0^\circ,90^\circ,180^\circ,270^\circ\}$ denote the predefined rotation angle set.
For each modality, we introduce an angle-specific Rotation Prompt Token set:
\begin{equation}
\mathcal{T}_m
=
\{
\mathbf{r}_{m}^{\theta}
\mid
\theta \in \Theta
\},
\quad
\mathbf{r}_{m}^{\theta} \in \mathbb{R}^{1 \times D},
\end{equation}
where $\mathbf{r}_{m}^{\theta}$ denotes the learnable Rotation Prompt Token for angle $\theta$.

During training, each sample is randomly assigned one rotation angle $\theta \in \Theta$.
The patch sequence is first reshaped into a 2D feature map, rotated by the selected angle, and then flattened back into a token sequence:
\begin{equation}
\mathbf{P}_m^{\theta}
=
\mathrm{Flatten}
\left(
\mathcal{R}_{\theta}
\left(
\mathrm{Reshape}
(
\tilde{\mathbf{P}}_m
)
\right)
\right),
\end{equation}
where $\mathcal{R}_{\theta}(\cdot)$ denotes rotation by $\theta$.

Then, the angle-specific Rotation Prompt Token $\mathbf{r}_{m}^{\theta}$ is concatenated with the corresponding rotated patch sequence to form the rotation-augmented token sequence:
\begin{equation}
\mathbf{R}_m^{\theta}
=
[
\mathbf{r}_{m}^{\theta},
\mathbf{P}_m^{\theta}
]
\in \mathbb{R}^{(N+1) \times D}.
\end{equation}

\subsection{View-Aware Mixture of Experts}

Building on Mixture-of-Experts (MoE) models~\cite{jacobs1991adaptive,shazeer2017outrageously,riquelme2021scaling}, VA-MoE adaptively activates shared and view-specific experts for the rotation-augmented token sequence $\mathbf{R}_m^{\theta}$ to refine the view-aware representation.
The shared experts capture common patterns across different UAV viewpoints, while the view-specific experts model viewpoint-dependent appearance variations induced by feature-space rotations.

Given $N_{\theta}=|\Theta|$ predefined rotation-induced views, we construct one shared expert pool and $N_{\theta}$ view-specific expert pools.
The shared expert pool contains $M_{\mathrm{sh}}$ experts, while each view-specific expert pool contains $M_{\mathrm{sp}}$ experts:
\begin{equation}
\begin{aligned}
\mathcal{E}^{\mathrm{sh}}
&=
\left\{
\mathcal{E}^{\mathrm{sh}}_{u}
\right\}_{u=1}^{M_{\mathrm{sh}}}, \\
\mathcal{E}^{\mathrm{sp}}_{j}
&=
\left\{
\mathcal{E}^{\mathrm{sp}}_{j,u}
\right\}_{u=1}^{M_{\mathrm{sp}}},
\quad
j=1,\dots,N_{\theta},
\end{aligned}
\end{equation}
where $\mathcal{E}^{\mathrm{sh}}$ denotes the shared expert pool, and $\mathcal{E}^{\mathrm{sp}}_{j}$ denotes the view-specific expert pool associated with the $j$-th rotation-induced view.
The numbers of shared experts and view-specific experts are independently configured, allowing the model to flexibly balance view-shared representation learning and view-specific adaptation.

To make the routing decision sensitive to spatial rotation patterns, VA-MoE first computes a spatially aware routing descriptor from the rotated patch tokens.
Let $\mathbf{P}_m^{\theta}$ denote the rotated patch token sequence in $\mathbf{R}_m^{\theta}$, and let $\mathbf{W}_s \in \mathbb{R}^{N \times D}$ be a learnable spatial weighting matrix.
The descriptor is obtained by element-wise spatial modulation followed by global average pooling:
\begin{equation}
\mathbf{d}_m^{\theta}
=
\mathrm{GAP}
\left(
\mathbf{P}_m^{\theta}
\odot
\mathbf{W}_s
\right),
\end{equation}
where $\mathbf{d}_m^{\theta}$ encodes the spatially weighted rotation pattern.

% Based on $\mathbf{d}_m^{\theta}$, two lightweight routing heads generate expert assignment logits for the shared experts and all view-specific experts:
Based on $\mathbf{d}_m^{\theta}$, two routing heads generate assignment logits for shared and view-specific experts:
\begin{equation}
\begin{aligned}
\boldsymbol{\ell}_m^{\mathrm{sh}}
&=
\phi^{\mathrm{sh}}
\left(
\mathbf{d}_m^{\theta}
\right), 
&
\boldsymbol{\ell}_m^{\mathrm{sp}}
&=
\phi^{\mathrm{sp}}
\left(
\mathbf{d}_m^{\theta}
\right).
\end{aligned}
\end{equation}

The corresponding routing probabilities are computed as:
\begin{equation}
\begin{aligned}
\boldsymbol{\rho}_m^{\mathrm{sh}}
&=
\mathrm{Softmax}
\left(
\boldsymbol{\ell}_m^{\mathrm{sh}}
\right), 
&
\boldsymbol{\rho}_m^{\mathrm{sp}}
&=
\mathrm{Softmax}
\left(
\boldsymbol{\ell}_m^{\mathrm{sp}}
\right),
\end{aligned}
\end{equation}
where $\boldsymbol{\rho}_m^{\mathrm{sh}}$ is defined over the $M_{\mathrm{sh}}$ shared experts, while $\boldsymbol{\rho}_m^{\mathrm{sp}}$ is defined over all $N_{\theta}M_{\mathrm{sp}}$ view-specific experts.
The view-specific branch computes routing probabilities over all view-specific experts and uses auxiliary view supervision to encourage view-aware expert selection.

For the shared expert branch, we select the expert with the highest routing probability:
\begin{equation}
u^{*}
=
\arg\max_{u}
\rho_{m,u}^{\mathrm{sh}}.
\end{equation}

Thus, only one shared expert is activated for each sample.
This Top-1 selection provides a compact view-shared representation pathway while avoiding redundant shared computation.

For notational simplicity, we flatten the two-level index $(j,u)$ of each view-specific expert into a single index $v \in \{1,\dots,N_{\theta}M_{\mathrm{sp}}\}$, and denote the corresponding expert as $\mathcal{E}^{\mathrm{sp}}_{v}$. For the view-specific expert branch, we select the Top-$K_{\mathrm{sp}}$ experts according to $\boldsymbol{\rho}_m^{\mathrm{sp}}$:
\begin{equation}
\mathcal{S}^{\mathrm{sp}}
=
\mathrm{TopK}
\left(
\boldsymbol{\rho}_m^{\mathrm{sp}},
K_{\mathrm{sp}}
\right).
\end{equation}

The routing weights of the selected view-specific experts are then normalized as:
\begin{equation}
\hat{\beta}_{v}
=
\frac{
\rho_{m,v}^{\mathrm{sp}}
}{
\sum_{q \in \mathcal{S}^{\mathrm{sp}}}
\rho_{m,q}^{\mathrm{sp}}
},
\quad
v \in \mathcal{S}^{\mathrm{sp}}.
\end{equation}

Finally, the output of VA-MoE is formulated as:
\begin{equation}
\tilde{\mathbf{R}}_m^{\theta}
=
\mathcal{E}^{\mathrm{sh}}_{u^{*}}
\left(
\mathbf{R}_m^{\theta}
\right)
+
\sum_{v \in \mathcal{S}^{\mathrm{sp}}}
\hat{\beta}_{v}
\mathcal{E}^{\mathrm{sp}}_{v}
\left(
\mathbf{R}_m^{\theta}
\right),
\end{equation}
where the first term denotes the output of the selected shared expert, which captures view-shared knowledge, and the second term denotes the weighted combination of selected view-specific experts, which provides flexible adaptation to viewpoint-dependent appearance variations.
In this way, VA-MoE combines view-shared knowledge and view-specific adaptation for aerial pedestrian representation learning under in-plane rotations and UAV viewpoint changes.

The refined sequence is denoted as $\tilde{\mathbf{R}}_m^{\theta}$.
The output token corresponding to the Rotation Prompt Token is denoted as $\tilde{\mathbf{r}}_m^{\theta}$ and is used for subsequent ReID optimization.

\subsection{Optimization Objective}

The overall training objective consists of ReID supervision and an auxiliary routing objective.
The ReID supervision is applied to three types of representations, including the CLS-token representation, the enhancement-token representation, and the view-aware representation generated by VA-MoE.

Following common ReID optimization practice, for a given feature representation $\mathbf{x}$, the ReID loss is defined as:
\begin{equation}
\mathcal{L}_{\mathrm{reid}}(\mathbf{x})
=
\mathcal{L}_{\mathrm{id}}(\mathbf{x})
+
\mathcal{L}_{\mathrm{tri}}(\mathbf{x}),
\end{equation}
where $\mathcal{L}_{\mathrm{id}}$ and $\mathcal{L}_{\mathrm{tri}}$ denote the cross-entropy identification loss~\cite{idloss} and the triplet loss~\cite{triloss}, respectively.

For VA-MoE, we introduce an auxiliary routing objective to guide expert selection.
The router generates routing logits for the view-specific expert pools.
To obtain view-level predictions, we first average the expert logits within each view-specific group:
\begin{equation}
\bar{\ell}_{m}^{\mathrm{sp}}(j)
=
\frac{1}{M_{\mathrm{sp}}}
\sum_{u=1}^{M_{\mathrm{sp}}}
\ell_{m}^{\mathrm{sp}}(j,u),
\quad
j=1,\dots,N_{\theta},
\end{equation}
where $M_{\mathrm{sp}}$ denotes the number of experts in each view-specific expert pool, $N_{\theta}$ denotes the number of predefined rotation-induced views, and $\bar{\ell}_{m}^{\mathrm{sp}}(j)$ denotes the view-level logit of modality $m$ for the $j$-th view-specific group.
Let $y^{\theta}$ denote the supervision label corresponding to the applied feature rotation.
The view-supervision loss is then defined as:
\begin{equation}
\mathcal{L}_{\mathrm{view}}
=
\frac{1}{2}
\sum_{m \in \{R,T\}}
\mathcal{L}_{\mathrm{ce}}
(
\bar{\boldsymbol{\ell}}_{m}^{\mathrm{sp}},
y^{\theta}
),
\end{equation}
where $\mathcal{L}_{\mathrm{ce}}$ denotes the cross-entropy loss, which encourages view-specific expert selection consistent with the applied feature rotation.

Meanwhile, $\mathcal{L}_{\mathrm{lb}}^{\mathrm{sh}}$ and $\mathcal{L}_{\mathrm{lb}}^{\mathrm{sp}}$ denote the load-balancing losses~\cite{shazeer2017outrageously,riquelme2021scaling} for the shared expert pool and the view-specific expert pools, respectively.
They are used to prevent routing collapse and encourage balanced utilization of both shared and view-specific experts.
Therefore, the routing objective is formulated as:
\begin{equation}
\mathcal{L}_{\mathrm{router}}
=
(1-\lambda)
\mathcal{L}_{\mathrm{view}}
+
\lambda
(
\mathcal{L}_{\mathrm{lb}}^{\mathrm{sh}}
+
\mathcal{L}_{\mathrm{lb}}^{\mathrm{sp}}
),
\end{equation}
where $\lambda$ balances view supervision and load balancing.

Finally, the overall optimization objective is written as:
\begin{equation}
\begin{aligned}
\mathcal{L}_{\mathrm{total}}
&=
\mathcal{L}_{\mathrm{reid}}
(
[
\mathbf{c}_R,
\mathbf{c}_T
]
)
+
\mathcal{L}_{\mathrm{reid}}
(
[
\mathbf{e}_R,
\mathbf{e}_T
]
)
\\
&\quad+
\mathcal{L}_{\mathrm{reid}}
(
[
\tilde{\mathbf{r}}_R^{\theta},
\tilde{\mathbf{r}}_T^{\theta}
]
)
+
\mathcal{L}_{\mathrm{router}},
\end{aligned}
\end{equation}
where the three ReID losses optimize the CLS-token identity representation, the GCE-based enhancement-token representation, and the VA-MoE Rotation Prompt Token representation, respectively. 
The auxiliary routing objective guides the router to select view-specific expert groups consistent with the applied feature rotation while maintaining balanced utilization of shared and view-specific experts.

\section{Experiments}

\begin{table*}[t]
\centering
\caption{Performance comparison with representative methods on the proposed MAP1233 dataset. \\ The best results are highlighted in \textbf{bold}, and the second-best results are \underline{underlined}.}
\label{tab:main_results}
% \small
\begingroup
\setlength{\arrayrulewidth}{0.4pt}
\renewcommand{\arraystretch}{1.08}
\makebox[\textwidth][c]{
\begin{tabular}{c|c|c|cccc|cccc|cccc}
\hline
\multicolumn{3}{c|}{Method} & \multicolumn{4}{c|}{RGB + TIR} & \multicolumn{4}{c|}{RGB} & \multicolumn{4}{c}{TIR} \\
\hline
Type & Venue & Name & mAP & R@1 & R@5 & R@10 & mAP & R@1 & R@5 & R@10 & mAP & R@1 & R@5 & R@10 \\
\hline

\multirow{6}{*}{\makecell[c]{Ground\\Single-modal}}
& CVPR2016 & ResNet50~\cite{resnet} & 14.0 & 22.3 & 40.1 & 50.2 & 5.4 & 9.0 & 20.3 & 28.3 & 5.1 & 8.0 & 18.6 & 26.1 \\
& ICLR2021 & ViT~\cite{vit} & 47.1 & 61.7 & 78.9 & 85.0 & 26.1 & 37.2 & 53.9 & 62.1 & 12.7 & 19.8 & 35.8 & 44.5 \\
& ICCV2021 & TransReID~\cite{transreid} & 40.8 & 52.7 & 69.5 & 76.2 & 21.0 & 26.5 & 39.9 & 46.9 & 10.4 & 12.6 & 23.6 & 30.4 \\
& AAAI2023 & CLIP-ReID~\cite{clipreid} & 44.5 & 59.3 & 75.8 & 82.2 & 24.7 & 34.7 & 52.0 & 60.4 & 11.3 & 17.6 & 32.9 & 41.4 \\
& AAAI2025 & CLIMB-ReID~\cite{climbreid} & 42.1 & 56.3 & 74.0 & 81.5 & 22.7 & 33.5 & 51.7 & 59.6 & 10.9 & 15.8 & 30.3 & 38.5 \\
& AAAI2025 & EDA~\cite{zhao2025nightreid} & 42.9 & 57.1 & 74.6 & 81.8 & 23.4 & 34.2 & 51.1 & 59.4 & 12.8 & 19.6 & 35.4 & 43.7 \\
\hline

\multirow{5}{*}{\makecell[c]{UAV\\Single-modal}}
& MM2022 & RotTrans~\cite{rottrans} & 48.2 & 63.3 & 79.2 & 84.8 & 26.6 & 37.5 & 54.3 & 62.5 & 13.3 & 20.2 & 36.5 & 45.3 \\
& CVPR2024 & VDT~\cite{vdt} & 45.4 & 60.3 & 77.0 & 83.2 & 25.1 & 35.4 & 52.5 & 61.1 & 11.8 & 18.5 & 33.7 & 42.7 \\
& CVPR2025 & SeCap~\cite{secap} & 46.6 & 61.0 & 78.0 & 84.2 & 25.7 & 36.6 & 53.4 & 61.6 & 12.4 & 19.1 & 35.0 & 43.7 \\
& AAAI2026 & SVPR-ReID~\cite{svprreid} & 46.1 & 61.6 & 77.4 & 83.9 & 23.5 & 34.5 & 48.0 & 55.1 & 11.2 & 17.3 & 33.1 & 41.6 \\
& CVPR2026 & ViSA~\cite{visa} & 48.4 & 63.8 & 79.3 & 85.0 & 26.5 & 37.7 & 55.2 & 63.5 & 13.7 & 21.2 & 39.0 & 48.0 \\
\hline

\multirow{12}{*}{\makecell[c]{Ground\\Multi-modal}}
& AAAI2021 & PFNet~\cite{zheng2021rgbnt201} & 19.2 & 25.6 & 45.3 & 56.1 & 8.6 & 14.1 & 26.8 & 34.7 & 7.4 & 12.6 & 25.1 & 33.4 \\
& AAAI2024 & HTT~\cite{htt} & 47.5 & 62.2 & 78.8 & 84.7 & 26.1 & 37.2 & 55.1 & 63.2 & 13.5 & 20.8 & 37.2 & 45.6 \\
& AAAI2024 & TOP-ReID~\cite{top} & 43.3 & 56.6 & 74.6 & 81.8 & 24.5 & 31.2 & 45.2 & 52.3 & 9.6 & 11.9 & 23.4 & 30.5 \\
& CVPR2024 & EDITOR~\cite{editor} & 37.4 & 48.4 & 67.3 & 75.3 & 20.4 & 25.6 & 40.1 & 47.7 & 10.3 & 13.6 & 25.7 & 32.8 \\
& AAAI2025 & MambaPro~\cite{mambapro} & 35.4 & 45.7 & 62.1 & 68.9 & 21.2 & 29.2 & 44.1 & 51.6 & 10.9 & 15.4 & 28.0 & 35.7 \\
& AAAI2025 & DeMo~\cite{demo} & \underline{49.0} & \underline{64.6} & \underline{79.8} & \underline{85.5} & \underline{26.7} & \underline{38.0} & 55.5 & \underline{64.0} & 13.8 & 21.4 & \underline{39.9} & \underline{48.5} \\
& ICML2025 & MFRNet~\cite{MFRnet} & 47.4 & 63.2 & 78.6 & 84.3 & 26.2 & 37.8 & \underline{55.7} & 63.7 & \underline{14.0} & \underline{22.1} & 38.8 & 47.7 \\
& TIP2025 & PromptMA~\cite{promptma} & 48.6 & 62.4 & 78.1 & 83.6 & 26.2 & 36.2 & 53.1 & 61.0 & 13.6 & 20.3 & 35.2 & 43.8 \\
& NeurIPS2025 & UGG-ReID~\cite{ugg} & 41.1 & 56.5 & 74.2 & 80.3 & 22.4 & 31.7 & 49.4 & 58.1 & 12.7 & 20.0 & 37.4 & 46.7 \\
& NeurIPS2025 & MDReID~\cite{mdreid} & 44.7 & 60.7 & 77.2 & 83.1 & 24.3 & 35.1 & 51.7 & 59.7 & 13.7 & 21.5 & 37.6 & 46.3 \\
& AAAI2026 & Signal~\cite{signal} & 44.6 & 60.2 & 76.0 & 82.3 & 24.8 & 35.5 & 53.2 & 61.5 & 13.0 & 20.2 & 37.1 & 45.8 \\
& AAAI2026 & ProxyTTT~\cite{proxyttt} & 43.8 & 59.4 & 75.8 & 82.1 & 24.4 & 35.0 & 52.6 & 60.8 & 12.8 & 20.0 & 36.8 & 45.6 \\
\hline

& - & MVCE & \textbf{53.1} & \textbf{67.0} & \textbf{83.2} & \textbf{88.5} & \textbf{28.6} & \textbf{39.2} & \textbf{56.6} & \textbf{64.9} & \textbf{15.3} & \textbf{23.0} & \textbf{40.0} & \textbf{49.0} \\
\hline
\end{tabular}%
}
\endgroup
\end{table*}

\subsection{Evaluation Protocol}
We follow the split and cross-camera protocol defined in Sec.~III-C, and report the cumulative matching characteristic (CMC) at R@1, R@5, and R@10, as well as mean Average Precision (mAP).

\subsection{Implementation Details}
Our framework is implemented in PyTorch~\cite{pytorch} and trained on a single NVIDIA GeForce RTX 3090 GPU. We adopt a ViT-B/16 backbone pre-trained on ImageNet-21K~\cite{imagenet}. All RGB and TIR images are resized to 224$\times$224. Standard data augmentations, including random horizontal flipping, random cropping, and random erasing~\cite{random}, are applied during training. The model is optimized using SGD with a momentum of 0.9 and a weight decay of $1\times10^{-4}$. We train the network for 120 epochs with an initial learning rate of 0.009. A linear warm-up strategy is applied during the first 10 epochs, and the learning rate is decayed by a factor of 0.1 at the 40th and 70th epochs. The batch size is set to 64 RGB-TIR pairs. The predefined rotation angle set in FRA is $\Theta=\{0^\circ,90^\circ,180^\circ,270^\circ\}$. We adopt a hierarchical sampler with $P=8$ identities and $K=8$ RGB-TIR pairs for each identity in every mini-batch. For the default architectural setting, LFE is inserted into the first four Transformer blocks (layers 0--3). VA-MoE is applied after the 11th Transformer block, with each expert implemented as a Transformer block. We set $\lambda=0.1$, $M_{\mathrm{sh}}=3$, $M_{\mathrm{sp}}=2$, and use Top-2 routing for the view-specific branch.
For single-modal evaluation, the unavailable modality is filled with zero-valued images without architecture-specific modifications.

\subsection{Comparison with Representative Methods}
We evaluate our framework against representative methods from both single-modal and multi-modal settings. To adapt prior methods to our paired RGB-TIR benchmark, we follow a minimal-modification protocol for fair comparison. For single-modal methods such as TransReID~\cite{transreid} and RotTrans~\cite{rottrans}, we extract one descriptor from each modality, concatenate the RGB and TIR CLS tokens, and use a linear layer to project the fused feature back to the original descriptor dimension. For multi-modal methods originally designed for three-modal inputs, we replace the absent modality with a zero-filled image of the same spatial size, while keeping the original network architecture and training pipeline unchanged. This strategy maintains the original input format without introducing additional method-specific modifications. The results are summarized in Table~\ref{tab:main_results}.

% \textbf{Overall Performance.}
% As reported in Table~\ref{tab:main_results}, paired RGB and TIR inputs consistently outperform using either modality alone, confirming the necessity of jointly exploiting complementary information from both modalities for effective multi-modal aerial person retrieval on MAP1233.
% The comparison among single-modal methods shows that UAV-oriented designs are more suitable for MAP1233 than generic ReID backbones, with RotTrans~\cite{rottrans} achieving 48.2\% mAP and outperforming TransReID~\cite{transreid} by 7.4\% mAP. This improvement indicates that viewpoint and rotation variations caused by UAV motion are key challenges in this benchmark, and explicitly modeling aerial viewpoint changes is beneficial for aerial person ReID.
% Ground multi-modal methods such as DeMo~\cite{demo} and PromptMA~\cite{promptma} benefit from multi-modal representation learning, achieving 49.0\% and 48.6\% mAP, respectively. These methods mainly focus on multi-modal representation learning under relatively fixed ground-camera scenarios, whereas MAP1233 further requires the model to handle dynamic UAV viewpoints together with modality heterogeneity. In contrast, MVCE jointly addresses modality heterogeneity through MME and UAV-induced viewpoint variation through VA-MoE. As a result, MVCE achieves 53.1\% mAP and 67.0\% R@1, surpassing the strongest compared multi-modal method by 4.1\% mAP and 2.4\% R@1. These results demonstrate that multi-modal aerial person ReID requires not only effective multi-modal interaction but also view-aware representation learning.

\textbf{Overall Performance.}
As reported in Table~\ref{tab:main_results}, paired RGB and TIR inputs consistently outperform either modality alone, confirming the benefit of using both modalities on MAP1233.
Among single-modal methods, UAV-oriented designs are more suitable than generic ReID backbones, with RotTrans~\cite{rottrans} achieving 48.2\% mAP and outperforming TransReID~\cite{transreid} by 7.4\% mAP, which indicates the importance of modeling UAV-induced viewpoint and rotation variations.
Ground multi-modal methods such as DeMo~\cite{demo} and PromptMA~\cite{promptma} benefit from modality fusion, achieving 49.0\% and 48.6\% mAP, respectively, but are mainly designed for relatively fixed ground-camera scenarios.
In contrast, MVCE jointly addresses modality heterogeneity through MME and viewpoint variation through VA-MoE, achieving 53.1\% mAP and 67.0\% R@1.
It surpasses the strongest compared multi-modal method by 4.1\% mAP and 2.4\% R@1, indicating that both multi-modal interaction and view-aware representation learning are needed.

\begin{table}[h]
\centering
\caption{Ablation of the proposed modules.}
\label{tab:ablation_components}
\footnotesize
\renewcommand{\arraystretch}{1.15}
\setlength{\tabcolsep}{2.2pt}

\begin{tabular}{@{}C{3.4em}|C{2.6em}C{2.6em}C{4.2em}|*{4}{C{2.65em}}@{}}
\hline
\multirow{2}{*}{Setting}
& \multicolumn{3}{c|}{Modules}
& \multirow{2}{*}{mAP}
& \multirow{2}{*}{R@1}
& \multirow{2}{*}{R@5}
& \multirow{2}{*}{R@10} \\
\cline{2-4}
& LFE & GCE & VA-MoE & & & & \\
\hline

(a) & - & - & - & 47.1 & 61.7 & 78.9 & 85.0 \\
(b) & $\checkmark$ & - & - & 50.4 & 63.5 & 80.9 & 86.6 \\
(c) & - & $\checkmark$ & - & 49.6 & 63.8 & 80.5 & 86.6 \\
(d) & - & - & $\checkmark$ & 50.1 & 63.9 & 80.7 & 86.9 \\
(e) & $\checkmark$ & $\checkmark$ & - & 51.4 & 64.7 & 81.2 & 87.0 \\
(f) & $\checkmark$ & $\checkmark$ & $\checkmark$
& \textbf{53.1} & \textbf{67.0} & \textbf{83.2} & \textbf{88.5} \\

\hline
\end{tabular}
\end{table}

\begin{table}[h]
\centering
\caption{LFE at different Transformer layers.}
\label{tab:lfe_layers}
\footnotesize
\renewcommand{\arraystretch}{1.15}
\setlength{\tabcolsep}{5pt}

\begin{tabular}{l|cccc}
\hline
Layers & mAP & R@1 & R@5 & R@10 \\
\hline
None (baseline) & 47.1 & 61.7 & 78.9 & 85.0 \\
$\{0\}$ & 48.6 & 62.0 & 79.3 & 85.8 \\
$\{0,1\}$ & 49.6 & 62.7 & 80.3 & 86.3 \\
$\{0,1,2\}$ & 49.7 & 63.2 & 80.6 & 86.6 \\
$\{0,1,2,3\}$ & \textbf{50.4} & \textbf{63.5} & \textbf{80.9} & \textbf{86.6} \\
$\{0,1,2,3,4\}$ & 50.1 & 63.3 & 80.5 & 86.6 \\
$\{0,1,2,3,4,5\}$ & 49.6 & 62.8 & 79.8 & 86.2 \\
$\{0,1,2,3,4,5,6\}$ & 49.6 & 62.4 & 80.4 & 86.6 \\
\hline
\end{tabular}
\end{table}

\subsection{Ablation Study}
We conduct ablation studies on MAP1233 to evaluate each proposed module.
Table~\ref{tab:ablation_components} reports the contribution of each module from two aspects: multi-modal interaction and viewpoint-aware adaptation. The baseline dual-stream ViT obtains 47.1\% mAP and 61.7\% R@1. Introducing LFE alone improves the mAP to 50.4\%, indicating that spatially aligned patch-level interaction exploits local details from the paired RGB-TIR observations.
GCE improves the baseline to 49.6\% mAP and 63.8\% R@1. By exchanging global enhancement tokens between the two streams, GCE enables semantic information from one modality to be propagated in Transformer layers.
When the viewpoint-aware branch is introduced, the model reaches 50.1\% mAP and 63.9\% R@1, showing that viewpoint variation is another key challenge beyond modality heterogeneity. 
This branch consists of FRA and VA-MoE, where FRA provides rotation-induced token representations and VA-MoE performs view-aware expert adaptation.
Combining LFE and GCE improves the mAP to 51.4\%, confirming the complementarity between local fine-grained interaction and global semantic exchange. The full model achieves the best performance, with 53.1\% mAP and 67.0\% R@1, outperforming the baseline by 6.0\% mAP and 5.3\% R@1. This indicates that viewpoint-aware expert learning enhances identity discrimination after multi-modal interaction.

\subsection{Discussion}

\textbf{Discussion on LFE. }
To analyze the LFE module, we investigate its optimal interaction depth. As shown in Table~\ref{tab:lfe_layers}, inserting LFE into the shallow layers, especially layers 0 to 3, achieves the highest mAP of 50.4\%. Extending LFE to additional layers does not bring further improvement and may slightly degrade performance. This is consistent with the characteristics of RGB-TIR data: early layers capture shared low-level structural features such as edges and shapes, making them a natural stage for calibrating spatial and texture misalignments. In contrast, over-extending localized interaction into later layers may disturb more abstract semantic representations, leading to limited additional benefit.

\begin{figure}[t]
    \centering
    % \hspace*{-1.0cm}
    \includegraphics[width=1.0\linewidth, trim=0pt 2pt 2pt 2pt, clip]{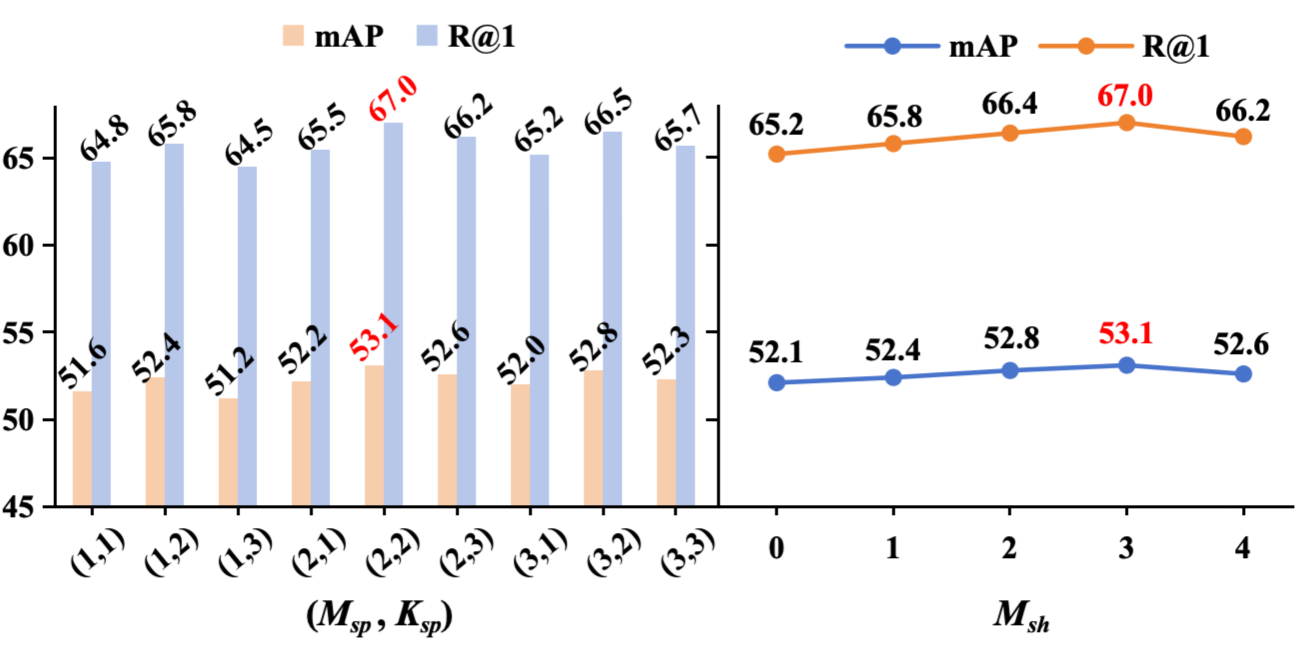}
    \caption{Ablation study on VA-MoE expert configuration. 
    Left: effect of $M_{\mathrm{sp}}$ and $K_{\mathrm{sp}}$. Right: effect of $M_{\mathrm{sh}}$.}
    \label{fig:expert}
\end{figure}

\textbf{Design and Configuration of VA-MoE.}
We analyze VA-MoE from view-specific and shared expert configurations.
As shown in the left panel of Fig.~\ref{fig:expert}, $M_{\mathrm{sp}}=2$ and $K_{\mathrm{sp}}=2$ achieve the best performance, indicating that view-specific capacity with sparse routing is sufficient for viewpoint-dependent adaptation.
Using fewer experts limits representation ability, while more experts or a larger $K_{\mathrm{sp}}$ may introduce redundant routing.
As shown in the right panel of Fig.~\ref{fig:expert}, performance improves until $M_{\mathrm{sh}}=3$ and then decreases, showing that shared experts are necessary but excessive shared capacity may weaken view-specific adaptation.
Therefore, we set $M_{\mathrm{sp}}=2$, $K_{\mathrm{sp}}=2$, and $M_{\mathrm{sh}}=3$ by default.

\begin{table}[h]
\centering
\caption{Ablation of rotation intervals in FRA.}
\label{tab:ablation_rotation_angles}
\footnotesize
\renewcommand{\arraystretch}{1.6} % 调大上下间距
\setlength{\tabcolsep}{7pt}       % 调大左右间距

\begin{tabular}{c!{\vrule width 0.4pt}c!{\vrule width 0.4pt}cc}
\hline
Rotation Interval
& Rotation Angles
& mAP & R@1 \\
\hline

$45^\circ$
& \makecell[c]{$\{0^\circ, 45^\circ, 90^\circ, 135^\circ,$\\
$180^\circ, 225^\circ, 270^\circ, 315^\circ\}$}
& 52.7 & 66.2 \\

\hline

$\boldsymbol{90^\circ}$
& $\mathbf{\{0^\circ, 90^\circ, 180^\circ, 270^\circ\}}$
& \textbf{53.1} & \textbf{67.0} \\

\hline

$180^\circ$
& $\{0^\circ, 180^\circ\}$
& 52.3 & 65.6 \\

\hline
\end{tabular}
\end{table}

\textbf{Rotation Intervals in FRA.}
We investigate different rotation intervals in the FRA module. As shown in Table~\ref{tab:ablation_rotation_angles}, a dense $45^\circ$ interval uses eight angles and achieves 52.7\% mAP and 66.2\% R@1. Although this setting provides finer angular coverage, it may introduce redundant rotation states for feature-level augmentation. When the interval is enlarged to $180^\circ$, only two opposite rotations are used, leading to limited viewpoint coverage and lower performance. In contrast, the $90^\circ$ interval, corresponding to $\{0^\circ, 90^\circ, 180^\circ, 270^\circ\}$, achieves the best performance with 53.1\% mAP and 67.0\% R@1. This result suggests that orthogonal rotations provide a better balance between angular coverage and spatial-grid preservation for modeling UAV viewpoint changes.
% \textbf{Rotation Intervals in FRA.} As shown in Table~\ref{tab:ablation_rotation_angles}, the $90^\circ$ interval achieves the best performance with 53.1\% mAP and 67.0\% R@1. A denser $45^\circ$ interval introduces redundant rotation states, while a coarser $180^\circ$ interval provides insufficient viewpoint coverage. Thus, orthogonal rotations offer a better balance between angular coverage and spatial-grid preservation.

% \begin{figure}[!t]
% \centering
% \includegraphics[width=0.95\linewidth]{img/gradcam.png}
% \caption{Grad-CAM visualizations of our framework.}
% \label{fig:vis_gradcam}

% \vspace{0.5cm}

% \includegraphics[width=0.95\linewidth]{img/tsne.png}
% \caption{Visualization of feature distributions with t-SNE. Different colors refer to different IDs, while different shapes refer to different modalities.}
% \label{fig:vis_tsne}
% \end{figure}

\begin{figure}[t]
    \centering
    % \hspace*{-1.0cm}
    \includegraphics[width=1.0\linewidth]{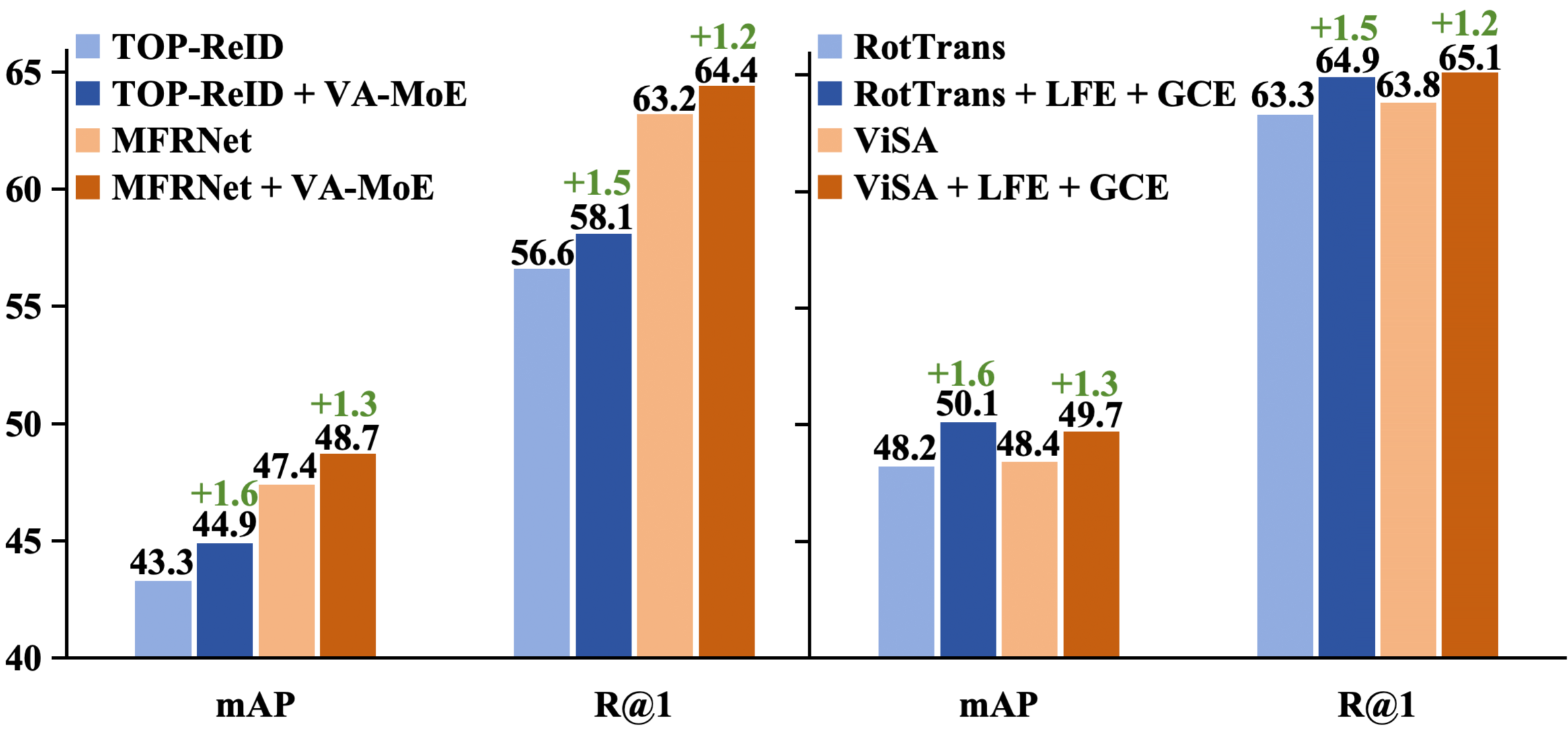}
    \caption{Plug-in evaluation of the proposed modules on MAP1233.}
    \label{fig:plug_in}
\end{figure}

\textbf{Plug-in Evaluation. }
To evaluate the transferability of our designs, we integrate VA-MoE into representative multi-modal methods and insert LFE and GCE into representative aerial ReID methods. As shown in Fig.~\ref{fig:plug_in}, both designs consistently improve their corresponding baselines, indicating that the proposed modality-interaction and viewpoint-aware designs can serve as plug-in components for existing frameworks.

% \subsection{Visualization}

% \textbf{Grad-CAM. }As shown in Fig.~\ref{fig:vis_gradcam}, under clear modality heterogeneity, the baseline is easily distracted by background structures or thermal clutter. With the progressive introduction of LFE, GCE, and VA-MoE, the attention maps become increasingly focused on pedestrian regions, indicating that the proposed modules gradually enhance multi-modal perception and viewpoint-aware discrimination. 

% \textbf{t-SNE. }As shown in Fig.~\ref{fig:vis_tsne}, the baseline features are scattered and exhibit a clear modality gap between RGB and TIR samples. As LFE, GCE, and VA-MoE are introduced, samples from the same identity become more compact, while different identities become more separable. This demonstrates that the proposed modules improve multi-modal representation learning and feature discriminability.

% \FloatBarrier
\section{Conclusion}

In this paper, we first propose and define the task of multi-modal aerial person re-identification, which aims to identify pedestrians from multi-modal aerial images under dynamic UAV viewpoints and challenging illumination conditions. To support this task, we construct MAP1233, a large-scale benchmark of its kind, which contains 131,628 spatially aligned RGB-TIR images of 1,233 identities. We also propose the Modality-View Collaborative Expert (MVCE) network, a dual-stream Transformer framework that jointly addresses modality heterogeneity and UAV-induced viewpoint variation. MME enhances cross-modal interaction through local fine-grained and global context modeling, while FRA and VA-MoE improve viewpoint-aware representation learning with feature-space rotations and view-aware experts. Experiments on MAP1233 show that MVCE outperforms existing ground multi-modal and UAV single-modal ReID methods, and ablation studies verify the effectiveness of each module. 
% A limitation of this work is that FRA only simulates in-plane rotations at multiples of $90^\circ$ and does not model pitch-induced perspective changes, and MAP1233 is collected with a single UAV model. Extending the benchmark to more platforms and viewpoint transformations is left for future work.

\bibliographystyle{IEEEtran} % 指定引用风格为 IEEE 标准
% \bibliography{refs_new}          % 导入 refs.bib 文件 (不需要写 .bib 后缀)
\bibliography{refs_deep_style}          % 导入 refs.bib 文件 (不需要写 .bib 后缀)

\end{document}